\documentclass[11pt]{article}
\usepackage[letterpaper,margin=1in]{geometry}
\usepackage{amsmath,amssymb,amsthm,mathtools,bm}
\usepackage{microtype,booktabs,array,enumitem}
\usepackage[numbers,sort&compress]{natbib}
\usepackage{xcolor}
\usepackage[draft]{hyperref}
\allowdisplaybreaks[2]
\setlist{leftmargin=*,itemsep=2pt,topsep=4pt}
\newtheorem{theorem}{Theorem}[section]
\newtheorem{lemma}[theorem]{Lemma}
\newtheorem{proposition}[theorem]{Proposition}

\theoremstyle{definition}
\newtheorem{definition}[theorem]{Definition}
\newcommand{\R}{\mathbb R}
\newcommand{\E}{\mathbb E}
\newcommand{\Prb}{\mathbb P}
\newcommand{\ip}[2]{\langle #1,#2\rangle}

\newcommand{\abs}[1]{\lvert #1\rvert}
\newcommand{\tr}{\operatorname{tr}}
\newcommand{\diag}{\operatorname{diag}}

\newcommand{\softO}{\widetilde O}
\newcommand{\A}{\mathcal A}
\newcommand{\X}{\mathcal X}
\newcommand{\C}{\mathcal C}
\newcommand{\B}{\mathbb B_2^d}
\newcommand{\wh}[1]{\widehat{#1}}

\newcommand{\aug}{\mathrm{aug}}
\title{Computationally Efficient Reinforcement Learning\\under Linear Bellman Completeness}
\author{Chenglin Fan}
\date{December 2026}
\begin{document}
\maketitle
\begin{abstract}
Linear Bellman completeness ensures that reinforcement learning is statistically tractable, but computational efficiency under stochastic transitions and unrestricted finite action sets has remained an open problem. We give an online learning algorithm under a boundedness assumption on the linear representation. With high probability, the algorithm finds a near-optimal policy using a number of episodes polynomial in the horizon, feature dimension, coefficient bound, and inverse accuracy. The sample complexity is independent of the number of actions and is quadratic in inverse accuracy up to logarithmic factors. The arithmetic running time is polynomial in all relevant parameters, including the number of actions. Our approach constructs linear exploration rewards through approximate policy search and compensates for estimation errors without exponential growth across the horizon. The algorithm requires neither a generative model nor an optimal planning oracle.
\end{abstract}

\section{Introduction}
Linear Bellman completeness (LBC) requires that Bellman backups of linear action-value functions remain linear in a given feature map. This is weaker than the linear MDP assumption~\cite{jin20linear}, which imposes a linear representation on the transition kernel itself. Although LBC permits statistically efficient learning, the challenge is to collect informative data in polynomial time using only online interaction.

Golowich and Moitra~\cite{golowich24} gave the first computationally efficient online algorithm for LBC with a constant number of actions. Their geometric bonuses lead to complexity exponents that grow with the number of actions. In Question 1.1 they ask for joint polynomial dependence on the horizon, feature dimension, number of actions, and inverse accuracy. Efficient algorithms are also known under explorability~\cite{zanette20francis} or deterministic transitions~\cite{wu25,mhammedi26}. We give the requested algorithm under Golowich and Moitra's coefficient boundedness assumption, allowing unknown stochastic transitions and arbitrary finite action sets.

Scaling a width bonus by the regression radius can create a circular dependence: the bonus enlarges the range of the regression targets and hence the radius needed to justify it. We construct bounded linear rewards using two approximate policy-search tests. The lower test bounds how negative the expected reward can be along any policy prefix. Its error coefficient is independent of the augmented regression radius, so the required compensation grows only linearly with the horizon. The upper test controls the cost of these rewards along the learned policy.

\subsection{Main result}
Let $H$ be the horizon, $d$ the feature dimension, and $B\ge1$ the known coefficient bound in Section~\ref{sec:model}: a linear function bounded by $V$ admits a representing vector of norm at most $BV$. We count arithmetic operations and feature evaluations at encountered states. The notation $\softO$ suppresses logarithmic factors in $H,d,B,1/\epsilon,1/\delta$.

\begin{theorem}[Main result]\label{thm:main}
Consider a finite-horizon linear Bellman complete MDP with the boundedness assumption of Section~\ref{sec:model}, an arbitrary finite action set $\A$, and unknown, possibly stochastic transition kernels. For every $0<\epsilon,\delta<1$, there is an online algorithm that returns an $\epsilon$-optimal policy with probability at least $1-\delta$, using at most
\[
    \softO\left(\frac{H^{13}B^{10}d^{17}}{\epsilon^2}\right)
\]
episodes. The arithmetic running time, including feature evaluations, is polynomial in $H$, $d$, $B$, $|\A|$, $1/\epsilon$, and $\log(1/\delta)$. The algorithm does not require a generative model, a reachability assumption, or an optimal planning oracle. The output can be taken to be a deterministic linear greedy Markov policy.
\end{theorem}

The episode bound is independent of the action set size and quadratic in inverse accuracy up to logarithms. The running time depends on the number of actions through greedy maximization at encountered states. The exponents of $H$, $B$, and $d$ are not optimized.

\subsection{Proof overview}
We seek exploration rewards that offset the errors of greedy policy search while preserving the linearity of Bellman backups. Under LBC, a pointwise confidence bonus such as $\|\phi(s,a)\|_{M^{-1}}$, where $M$ is a design matrix, need not have a linear backup. We avoid this requirement by constructing the linear reward directly at the preceding stage and proving optimism in expectation over policy prefixes.

Let $K(s)$ be the convex hull of the action features at state $s$, with support function $h_K(u)=\max_{z\in K}\langle u,z\rangle$. Let $w$ be the true parameter of an augmented value function, $\wh w$ its regression estimate, and $w^*$ the optimal parameter for the original task. Lemma~\ref{lem:bridge} gives the comparison
\[
 h_K(w^*)-\langle w,a\rangle
 \le \langle w^*-w,z^\circ\rangle+g_K(-r,w^*),
 \qquad
 g_K(u,v)=h_K(u)+h_K(v)-h_K(u+v),
\]
where $r=w-\wh w$, $a$ maximizes $\langle\wh w,z\rangle$, and $z^\circ$ maximizes $\langle w^*-r,z\rangle$. This separates the value difference at a common action from a nonnegative support-function gap of the kind used in~\cite{golowich24}. Both directions $(-r,w^*)$ are shared across states at a layer, so we can bound the expected gap rather than the supremum of the gap at each state. The gap is at most $2\|w^*\|$ and also at most the regression radius times a width $W_M(s)$ of the action features in whitened coordinates. The latter is a sum of support functions and therefore has a linear backup.

Fix a layer $h$ and a prefix $\rho$ ending at action $h-1$. Let $L=BH$ bound the optimal parameter norm, let $R$ be the augmented regression radius, and write $W_j=W_{M_j}$. Divide the two gap directions by $L$, and let $x_\rho$ be the expected feature at action $h-1$ and $y_\rho=(R/L)\E_\rho W_h(S_h)$. By LBC, each normalized gap has an expected value $x_\rho^\top b_g$ for an unknown parameter $b_g$ satisfying
\[
             0\le x_\rho^\top b_g\le y_\rho
             \quad\text{for all prefixes }\rho.
\]
These inequalities describe a convex outer set containing every gap parameter. If a barycentric spanner of this set consisted of columns with nonnegative expected rewards, a scaled sum of the columns would dominate all the expected gaps. This suggests constructing a linear reward parameter $c_h$ at stage $h-1$ by approximate spanner computation, without searching over gap directions.

We implement the separation tests for this convex set as auxiliary reward tasks. Given a candidate $b$, the lower test seeks to maximize $-x_\rho^\top b$, while the upper test seeks to maximize $x_\rho^\top b-y_\rho$. Each is a planning problem of the same type as the original task. Instead, we use ordinary backward policy search (PSDP) on the current designs. Its loss relative to any comparator $\rho$ is bounded by a task-dependent coefficient times
\[
                       D_\rho=\sum_{j<h}\E_\rho W_j(S_j).
\]
An observed violation yields a valid cut; otherwise the candidate satisfies relaxed inequalities whose error depends on $D_\rho$. A determinant-based spanner construction with these tests yields $c_h$ satisfying (Proposition~\ref{prop:reward})
\begin{align*}
 \E_\rho g_{K_h(S_h)}(u,v)
    &\le x_\rho^\top c_h+18d\eta+6dr_-D_\rho,\\
 x_\rho^\top c_h
    &\le 3dy_\rho+9d\eta+3dr_+D_\rho.
\end{align*}
Here $\eta$ is the test tolerance, and $r_-$ and $r_+$ are the regression error coefficients of the lower and upper tests. The former enters the bound on the gap, the latter the bound on the cost of the reward.

The first inequality leaves the error $6dr_-D_\rho$. We pay $Lc_h^\top\phi_{h-1}$ at action $h-1$ and $\beta_hW_h(S_h)$ upon arrival at layer $h$. In the backward induction, the width payment cancels the stage-$h$ part of the accumulated error. The residual is proportional to the preceding widths, so the coefficients obey
\[
                 \beta_{h-1}=\beta_h+6Ldr_-,\qquad \beta_H=0.
\]
The lower-test task has a bounded linear terminal reward, independent of the augmented confidence radius $R$. Hence its error coefficient $r_-$ does not depend on $R$, and the compensation grows only linearly across stages. The upper test may have a larger error: it affects the performance bound but not the magnitude of the payments used in the augmented regression. This separation permits all regression radii to be fixed in advance.

The resulting policy has suboptimality bounded by its own expected widths and a small additive tolerance. To reduce these widths, we follow the policy up to a designated stage and then choose a uniformly random signed-coordinate greedy action. Determinant growth bounds the sum of widths and the number of policy reconstructions. Section~\ref{sec:prelim} develops the regression tools, Section~\ref{sec:cert} constructs the rewards and proves optimism, and Section~\ref{sec:online} gives the online algorithm and its complexity analysis.

\subsection{Related work}
ELEANOR~\cite{zanette20eleanor} gives polynomial sample complexity at zero inherent Bellman error. Other statistical guarantees are available for low Bellman rank via OLIVE~\cite{jiang17}, low Bellman--Eluder dimension via GOLF~\cite{jin21golf}, and bilinear classes via BiLin-UCB~\cite{du21}. These statistical guarantees do not, in general, give polynomial-time implementations. Indeed, even linear realizability of the optimal value functions can coexist with computational hardness~\cite{kane22,liu23}.

For deterministic dynamics, Wu et al.~\cite{wu25} use null-space randomization; their computational guarantee relies on a linear optimization oracle over the full state--action feature space (Assumption~6). Mhammedi et al.~\cite{mhammedi26} construct policy covers through subspace recovery and spanners, using only action maximization at a given state and without our uniform coefficient bound. Their exact subspace recovery exploits deterministic transitions; here we instead replay policy prefixes, incurring a polynomial cost in $B$ but allowing stochastic transitions. Under feature diversity, Civitavecchia and Papini~\cite{civitavecchia25} obtain sublinear regret for greedy least-squares value iteration. Golowich and Moitra~\cite{golowich24offline} study low inherent Bellman error in the offline setting under single-policy coverage. We assume neither feature diversity nor a supplied coverage distribution.

Related results impose realizability on the values of policies rather than closure under Bellman backups. Mhammedi~\cite{mhammedi25} gives sample- and oracle-efficient learning under linear $Q^\pi$ realizability with polynomially many calls to a cost-sensitive classification oracle. For deterministic dynamics, Ke et al.~\cite{ke26} give an efficient policy-iteration algorithm in that model by freezing well-explored parts of the policy. Hardness for partial $q^\pi$ realizability~\cite{karimi25} or optimal-value realizability does not by itself establish hardness under LBC. The distinction is relevant here because the artificial reward tasks used by our separation tests must themselves have linear policy values.

\section{Preliminaries and regression}\label{sec:prelim}
\subsection{Model and assumptions}\label{sec:model}
Consider an episodic MDP with horizon $H\ge1$, stage-dependent measurable state spaces $\X_h$ (possibly infinite), a finite nonempty action set $\A$, initial distribution $\nu$, and unknown transition kernels $P_h$. At stage $h$, the learner observes the state, chooses an action, and observes the reward $R_h\in[-1,1]$ almost surely and the next state. Write $r_h(s,a)$ for the conditional mean reward. The feature maps $\phi_h:\X_h\times\A\to\R^d$ are given, measurable, and evaluable at encountered states. Each episode starts independently from $\nu$, and rewards and transitions obey the Markov property even for policies selected from earlier data. There is no reward after stage $H$. We write $[H]=\{1,\ldots,H\}$.

For a policy $\pi$, let $J(\pi)$ be its expected return and $Q_h^\pi,V_h^\pi$ its action and state values. Write $Q_h^*,V_h^*$ for the optimal values and $J^*=\E_\nu V_1^*(S_1)$. A prefix $\rho$ ending at action $k$ specifies all decisions through stage $k$; $\E_\rho$ includes the state reached immediately after that action. Prefixes may be randomized and history-dependent, although the policies returned by our algorithm are Markov.

\begin{definition}[Linear Bellman completeness]\label{def:lbc}
For every stage $h$, the mean reward is linear: $r_h(s,a)=\ip{\phi_h(s,a)}{\theta_h^r}$. For every $h<H$ and $v\in\R^d$, there is a vector $b\in\R^d$ such that
\begin{equation}\label{eq:lbc}
 \E\left[\max_{a'\in\A}\ip{v}{\phi_{h+1}(S',a')}\mid s,a\right]
 =\ip{\phi_h(s,a)}{b}.
\end{equation}
\end{definition}
We assume that feature vectors have norm at most one and that a known $B\ge1$ has the following property: if a linear function on the stage-$h$ state-action pairs is bounded in absolute value by $V$, it has a representing parameter of Euclidean norm at most $BV$. Redundant feature coordinates are allowed. Golowich and Moitra's Assumption 2.1 implies this property, and their completeness condition on bounded value parameters extends to~\eqref{eq:lbc} by positive homogeneity. We use bounded rewards rather than a separate unit-norm bound on $\theta_h^r$.

Write $K_h(s)=\operatorname{conv}\{\phi_h(s,a):a\in\A\}$ and $h_K(u)=\max_{z\in K}\langle u,z\rangle$. We omit the stage index on $K_h(s)$ when it is clear. Throughout, $\|x\|_M=\sqrt{x^\top Mx}$ for a positive definite matrix $M$, and $M\preceq N$ denotes the positive semidefinite order. Set $L=BH$. Bellman completeness, backward induction and boundedness yield $Q_h^*(s,a)=\ip{w_h^*}{\phi_h(s,a)}$ with $\|w_h^*\|\le L$.

\subsection{Closure under policy evaluation}
A bounded function $f:\X_{h+1}\to\R$ is \emph{Bellman-linear} if $\E[f(S')\mid s,a]$ is linear in $\phi_h(s,a)$. By~\eqref{eq:lbc}, the functions $s'\mapsto h_{K_{h+1}(s')}(u)$ and their fixed linear combinations are Bellman-linear. The class is also closed under uniformly bounded pointwise limits: conditional expectations converge by bounded convergence, and the coefficient bound yields a convergent subsequence of representing vectors. We use this closure to evaluate greedy policies under artificial reward tasks.

Let $\pi_{h,w}$ maximize $\ip{w}{\phi_h(s,a)}$, breaking ties in favor of the lexicographically largest feature vector and using a fixed action order for identical features. All greedy rules use this convention, since arbitrary state-dependent tie-breaking among distinct features need not preserve policy-evaluation closure.

\begin{lemma}[Greedy evaluation closure]\label{lem:closure}
For every $w,v\in\R^d$ and $h<H$, the function
\[
 s'\longmapsto \ip{v}{\phi_{h+1}(s',\pi_{h+1,w}(s'))}
\]
is Bellman-linear at stage $h+1$. Consequently, a fixed sequence of these greedy rules has linear conditional action values for any reward task with linear action rewards and Bellman-linear state rewards, where the conditional action value at a stage excludes its already-incurred state reward. A Bellman-linear terminal payment on arrival at the next stage is allowed as well. If the remaining absolute cumulative reward is bounded by $V$, a representing action-value parameter has norm at most $BV$.
\end{lemma}
\begin{proof}
Fix $u,v$ and abbreviate $K=K_{h+1}(s')$. For $t>0$, the directional difference quotient
\[
             \frac{h_K(u+tv)-h_K(u)}{t}
\]
is Bellman-linear and bounded by $\|v\|$ in absolute value. As $t\downarrow0$ it converges to the maximum of $\langle v,z\rangle$ over the maximizing face of $u$.

Now take $u=w+\sum_{i=1}^d\zeta^i e_i$. At every fixed state the maximizing feature is eventually the lexicographic choice for $w$ as $\zeta\downarrow0$, since the action set is finite. Applying bounded-limit closure first to the difference quotients and then as $\zeta\downarrow0$ proves the first claim. For the second, induct backward: the immediate mean reward is linear, and both the next state's payment and the linear value of its selected action have linear conditional expectations. The bound on the remaining return implies the parameter bound $BV$. This gives the policy-evaluation property of~\cite[Lemma C.3 and Corollary C.4]{golowich24} for the stated tie-breaking rule.
\end{proof}

\subsection{Widths and a comparison inequality}\label{sec:width}
Let $M\succeq\lambda I$, where $\lambda\ge1$, be a design matrix. We measure uncertainty in action comparisons by the coordinate widths of the whitened feature set. Choose $F$ with $F^\top F=M^{-1}$ (e.g., a Cholesky factor) and put $f_i=F^\top e_i$. Define
\begin{equation}\label{eq:width}
 W_M(s)=\sum_{i=1}^d\left[h_{K(s)}(f_i)+h_{K(s)}(-f_i)\right].
\end{equation}
This is the sum of the side lengths of the coordinate bounding box of $FK(s)$. For any $z,z'\in K(s)$,
\begin{equation}\label{eq:widthprops}
 \|z-z'\|_{M^{-1}}\le W_M(s),\qquad
 0\le W_M(s)\le 2d/\sqrt\lambda.
\end{equation}
The first bound is $\|F(z-z')\|_2\le\|F(z-z')\|_1$; the second uses $\|f_i\|\le1/\sqrt\lambda$. The width is a sum of support functions, hence is Bellman-linear for $h\ge2$, and is evaluable by $2d$ greedy maximizations. At stage one it is used only for exploration and analysis.

For a compact convex set $K$ in the unit ball, define its support-function gap by
\[
    g_K(u,v)=h_K(u)+h_K(v)-h_K(u+v).
\]
Subadditivity of the support function implies $g_K\ge0$. Choosing a maximizer of $v$, or one of $u$, gives
\begin{equation}\label{eq:gapbound}
 g_K(u,v)\le\min\left\{2\|v\|,\ \|u\|_M\,\operatorname{diam}(M^{-1/2}K)\right\}.
\end{equation}
In particular, if $\|u\|_M\le R/L$ and $\|v\|\le1$, then
\begin{equation}\label{eq:gapfamily}
 0\le g_K(u,v)\le\min\{2,(R/L)W_M(s)\}.
\end{equation}

\begin{lemma}[Shared-direction comparison]\label{lem:bridge}
Let $w^*,w,\wh w\in\R^d$, $r=w-\wh w$, and $K$ be a compact convex set. If $a$ maximizes $\ip{\wh w}{z}$ over $K$ and $z^\circ$ maximizes $\ip{w^*-r}{z}$ over $K$, then
\begin{equation}\label{eq:bridge}
 h_K(w^*)-\ip{w}{a}\le\ip{w^*-w}{z^\circ}+g_K(-r,w^*).
\end{equation}
\end{lemma}
\begin{proof}
Subtract the left-hand side from the right-hand side. Using $h_K(w^*-r)=\ip{w^*-r}{z^\circ}$, the difference is
\[
 h_K(-r)+\ip{r}{a}+\ip{\wh w}{a-z^\circ},
\]
which is nonnegative by the two maximizing properties.
\end{proof}
The first term of the comparison can be evaluated along a prefix extended by the greedy rule with parameter $w^*-r$, leaving the earlier state distributions unchanged. If $\|w^*\|\le L$ and $\|r\|_M\le R$, homogeneity gives $g_K(-r,w^*)=L g_K(-r/L,w^*/L)$, where the normalized directions satisfy~\eqref{eq:gapfamily}.

\subsection{Regression from replayed policy prefixes}\label{sec:reg}
During reconstruction, regressions use different reward tasks and policy suffixes. To obtain labels for the current task and suffix, we replay the policies that produced the design. At round $t$ the learner has a list $\mu_{h,1},\ldots,\mu_{h,t-1}$ of executable exploration prefixes ending at action $h$, each chosen before its original execution. Let $\chi_{h,i}$ be the feature observed in that execution. Define
\begin{equation}\label{eq:covdef}
 M_{h,t}=\lambda I+\sum_{i<t}\chi_{h,i}\chi_{h,i}^\top,\quad
 G_{h,t}=\lambda I+\sum_{i<t}C_{h,i},\quad
 C_{h,i}=\E_{\mu_{h,i}}[\phi_h\phi_h^\top].
\end{equation}
The observed design $M_{h,t}$ is computed by the algorithm; its population counterpart $G_{h,t}$ and the prefix second moments $C_{h,i}$ are used only in the analysis.

Fix a reward task and a greedy suffix after stage $h$. Its remaining action value is $\ip{w}{\phi_h(s,a)}$ by Lemma~\ref{lem:closure}. For each stored prefix, draw a fresh episode, replay the prefix, and execute the fixed suffix. Each replay independently resamples the signed coordinate used by the stored exploration rule. Record the feature $X_i$ at action $h$ and the remaining return $Y_i$, including the action reward at $h$ and all later payments (including terminal payments), but not the state payment already incurred at $h$. Set
\begin{equation}\label{eq:ridge}
 \Sigma=\lambda I+\sum_{i<t}X_iX_i^\top,\qquad
 \wh w=\Sigma^{-1}\sum_{i<t}X_iY_i.
\end{equation}
For an empty list take $\wh w=0$. The task and suffix are fixed before any samples for the call are drawn, so we may condition on all previous computations even when the tasks are chosen adaptively.

Appendix~\ref{app:concentration} proves the following joint concentration bound for the original designs and the fresh regressions.

\begin{lemma}[Fresh regression event]\label{lem:stat}
Suppose there are at most $T$ original exploration executions per stage and at most $Q_0$ adaptive regression calls in total. There is a universal constant $c$ such that if
\begin{equation}\label{eq:lambda}
 \lambda\ge c d\log\left(\frac{c H(T+1)(Q_0+1)}{\delta}\right),
\end{equation}
then, with probability at least $1-\delta$, simultaneously at all original exploration times and all regression calls,
\begin{equation}\label{eq:covcomparison}
 \tfrac12G_{h,t}\preceq M_{h,t}\preceq2G_{h,t},\qquad
 \tfrac12G_{h,t}\preceq\Sigma\preceq2G_{h,t}.
\end{equation}
If the remaining return used as the regression label is bounded in absolute value by $V$ almost surely, uniformly over starting state-action pairs for the fixed suffix, and $\|w\|\le BV$, the estimate in~\eqref{eq:ridge} satisfies
\begin{equation}\label{eq:conf}
 \|\wh w-w\|_{M_{h,t}}\le a_0 V,\qquad a_0=c_0B\sqrt\lambda,
\end{equation}
for an absolute constant $c_0$. The reward task and suffix may be chosen adaptively, provided both are fixed before the fresh episodes in their regression call are drawn.
\end{lemma}

\subsection{Comparator-dependent policy search}\label{sec:psdp}
Consider an auxiliary task ending at action $k$ with linear mean action rewards and Bellman-linear state rewards. A terminal state payment on arrival at $k+1$ is also allowed. Assume that at \emph{every} regression stage the remaining return used in~\eqref{eq:ridge} has absolute value at most $V$ almost surely, uniformly over starting state-action pairs and the greedy suffixes used by PSDP. It excludes the state payment already received at the starting stage. The suffix bound is needed since signed payments from different stages can cancel in the full return.

Run policy search by dynamic programming (PSDP~\cite{bagnell03,golowich24}) backward from $k$ to $1$. At stage $j$, estimate the value of the fixed suffix by~\eqref{eq:ridge} and set $\wh\pi_j=\pi_{j,\wh w_j}$. Keep the prefix lists and matrices $M_j$ fixed throughout. The following guarantee requires no coverage assumption on the comparator.

\begin{lemma}[Comparator-dependent planning error]\label{lem:comparator}
Under the preceding suffix-return assumption, on the event~\eqref{eq:conf} for every regression stage of ordinary PSDP, its output satisfies, for every comparator prefix $\rho$ ending at action $k$,
\begin{equation}\label{eq:comparator}
 J_{\mathrm{task}}(\rho)-J_{\mathrm{task}}(\wh\pi)
 \le a_0 V\sum_{j=1}^k\E_\rho W_{M_j}(S_j).
\end{equation}
\end{lemma}
\begin{proof}
Write $Q_j^{\wh\pi}(s,a)=\ip{w_j}{\phi_j(s,a)}$ for the remaining value of the fixed suffix. By Lemma~\ref{lem:closure} and the suffix-return bound, we may take $\|w_j\|\le BV$, so Lemma~\ref{lem:stat} applies. Telescoping the remaining values along $\rho$, with current-stage state payments canceling in action comparisons, gives
\[
 J_{\mathrm{task}}(\rho)-J_{\mathrm{task}}(\wh\pi)
 =\sum_{j=1}^k\E_\rho\left[Q_j^{\wh\pi}(S_j,A_j)-Q_j^{\wh\pi}(S_j,\wh\pi_j(S_j))\right].
\]
For every state and action, the bracket is at most
\[
 \ip{w_j-\wh w_j}{\phi_j(S_j,A_j)-\phi_j(S_j,\wh\pi_j(S_j))}
 \le a_0 V W_{M_j}(S_j),
\]
using greedy maximization,~\eqref{eq:conf}, and~\eqref{eq:widthprops}. Taking expectations and summing over $j$ proves the claim. The bound on each bracket is pointwise on the regression event, so the inequality holds simultaneously for all comparators.
\end{proof}

In particular, the width on the right is evaluated along the comparator, not the learned policy. We will use the corresponding error coefficient $a_0V$ separately for each separation task.

\section{Validated exploration rewards and optimism}\label{sec:cert}
Fix the design matrices and prefix lists at a reconstruction, and write $W_j=W_{M_j}$. We construct a linear reward at stage $h-1$ to dominate the possible gaps at layer $h$, then use PSDP on the augmented task. Let $R$ be the confidence radius for this last run and $\eta$ the tolerance for the separation tests. Their choices are given in Section~\ref{sec:params}.

\subsection{An outer set for Bellman gap parameters}
Fix $h\in\{2,\ldots,H\}$. For a policy prefix $\rho$ ending at action $h-1$, put
\begin{equation}\label{eq:prefixstats}
 x_\rho=\E_\rho\phi_{h-1}(S_{h-1},A_{h-1}),\quad
 y_\rho=(R/L)\E_\rho W_h(S_h),\quad
 D_\rho=\sum_{j<h}\E_\rho W_j(S_j).
\end{equation}
The last quantity measures uncertainty before layer $h$. We have $\|x_\rho\|\le1$ and $y_\rho,D_\rho\ge0$.

For all $u,v$ with $\|u\|_{M_h}\le R/L$ and $\|v\|\le1$, consider the gap $g_{K_h(S_h)}(u,v)$. It is Bellman-linear by Definition~\ref{def:lbc}, and is bounded by~\eqref{eq:gapfamily}. Hence a parameter $b_g$ exists with $\|b_g\|\le2B$ such that
\begin{equation}\label{eq:truegap}
 x_\rho^\top b_g=\E_\rho g_{K_h(S_h)}(u,v),\qquad
 0\le x_\rho^\top b_g\le y_\rho\quad\text{for every }\rho.
\end{equation}
We use these inequalities rather than the unknown parameters themselves.

Let $D=4B$ and $0<\eta\le1$. Introduce the compact convex set
\begin{equation}\label{eq:body}
 \C_h=\left\{b\in\R^d:\ \|b\|\le D,\quad
     -\eta\le x_\rho^\top b\le y_\rho+\eta\quad\text{for every prefix }\rho\right\}.
\end{equation}
The set contains every $b_g$ and satisfies
\begin{equation}\label{eq:innerball}
 \eta\B\subseteq\C_h\subseteq D\B.
\end{equation}
The inner inclusion follows from $\|x_\rho\|\le1$ and $y_\rho\ge0$. The slack $\eta$ thus gives a full-dimensional set even when reachable features have low rank. We access its constraints through policy search rather than enumeration.

\subsection{Testing a candidate parameter}
For $\|b\|\le D$, separating $b$ from the prefix constraints in~\eqref{eq:body} amounts to maximizing one of
\begin{align}
 J_-(\rho;b)&=-x_\rho^\top b,\label{eq:minus}\\
 J_+(\rho;b)&=x_\rho^\top b-y_\rho.\label{eq:plus}
\end{align}
The minus task pays $-b^\top\phi_{h-1}$ at its last action; the plus task pays $b^\top\phi_{h-1}$ there and $-(R/L)W_h(S_h)$ on arrival at $h$. Both have zero earlier payments. Their action rewards are linear and the terminal width is Bellman-linear, so the PSDP guarantee of Section~\ref{sec:psdp} applies. Bounding each suffix by the sum of the absolute payments gives the return bounds and error coefficients
\begin{equation}\label{eq:valradii}
 V_-=D,\qquad V_+=D+\frac{2dR}{L\sqrt\lambda},\qquad
 r_-=a_0D,\qquad r_+=a_0V_+.
\end{equation}
In particular, $r_-$ is independent of $R$, unlike $r_+$.

For each task, run PSDP on the frozen prefix lists using fresh regression episodes, obtaining $\wh\rho_-$ and $\wh\rho_+$. Execute each returned policy on an independent validation batch to estimate its $x_\rho$ and, for the plus test, $y_\rho$. Denote the estimates by $\wh x,\wh y$. We require
\begin{equation}\label{eq:meanerror}
 D\|\wh x-x_\rho\|\le\eta/4,\qquad \abs{\wh y-y_\rho}\le\eta/4.
\end{equation}
With at most $Q_0$ test calls, componentwise Hoeffding bounds and a union bound give~\eqref{eq:meanerror} for all independent validation batches with probability at least $1-\delta'$, provided each batch has size
\begin{equation}\label{eq:validationn}
 n_{\rm val}=\left\lceil c\frac{dD^2+V_+^2}{\eta^2}
            \log\frac{c d(Q_0+1)}{\delta'}\right\rceil.
\end{equation}
We use $V_+$ for both tests. The concentration bound is conditional on the selected candidate and test policy before each batch is drawn, so it also applies to adaptive calls.

If $\|b\|>D$, return the separating halfspace for the ball. Otherwise run the tests. When the estimated minus objective exceeds $2\eta$, return $-\wh x^\top b'\le3\eta/2$; when the estimated plus objective exceeds $2\eta$, return $\wh x^\top b'-\wh y\le3\eta/2$. Return the first such cut, or accept $b$ if neither test yields a violation.

\begin{lemma}[Valid cuts and approximate acceptance]\label{lem:separate}
Assume the regression event of Lemma~\ref{lem:stat} and the validation event~\eqref{eq:meanerror}. Each returned halfspace contains $\C_h$ and excludes the candidate. Each accepted candidate $b$ has norm at most $D$ and satisfies, for every prefix $\rho$ ending at action $h-1$,
\begin{align}
 -x_\rho^\top b&\le3\eta+r_-D_\rho,\label{eq:acceptlower}\\
 x_\rho^\top b&\le y_\rho+3\eta+r_+D_\rho.\label{eq:acceptupper}
\end{align}
\end{lemma}
\begin{proof}
For $b'\in\C_h$, the true objective of either test policy is at most $\eta$. Its estimated value at $b'$ is therefore at most $\eta+\eta/4$ in the minus test and $\eta+\eta/2$ in the plus test. Both halfspaces contain $\C_h$ and exclude $b$, whose estimated objective exceeds $2\eta$. The ball cut is valid by definition of $\C_h$.

If $b$ is accepted, each test policy has true objective at most $5\eta/2$. Apply Lemma~\ref{lem:comparator} to the two tasks with their respective suffix-return bounds~\eqref{eq:valradii}. The error is measured along $\rho$, giving~\eqref{eq:acceptlower} and~\eqref{eq:acceptupper} for every prefix.
\end{proof}

\subsection{From accepted parameters to a spanner}\label{sec:spanner}
To combine the inequalities obtained from the tests, we need a small family of accepted vectors whose bounded linear combinations contain every possible gap parameter. Ordinary barycentric spanners use points inside the underlying convex set. Here bounded accepted points outside the set are sufficient, since the proof uses only valid cuts and a bound on the representation coefficients.

\begin{lemma}[Spanner from one-sided cuts]\label{lem:spanner}
Let $C$ be an unknown compact convex set with $\eta\B\subseteq C\subseteq D\B$, where $0<\eta\le D$. Suppose an oracle either accepts a point of norm at most $D$ or returns a separating halfspace containing $C$ but not that point. Suppose also that the vectors $\eta e_i$ are permitted as accepted points. With $O(d^4\log^3(2D/\eta))$ oracle calls and polynomially many arithmetic operations per call, one can construct a nonsingular matrix $S=[b_1,\ldots,b_d]$ of accepted columns such that
\begin{equation}\label{eq:spanner}
       C\subseteq S[-3,3]^d.
\end{equation}
The conclusion requires no assertion that the accepted columns belong to $C$.
\end{lemma}
\begin{proof}
For a unit vector $v$, Appendix~\ref{app:ellipsoid} gives a procedure returning an accepted point $b$ with $v^\top b\ge\max_{x\in C}v^\top x-\eta/8$, using $O(d^2\log^2(2D/\eta))$ oracle calls and no membership test for $C$.

Initialize $S=\eta I$. Scan the columns, applying weak optimization in the two unit directions proportional to $\pm S^{-\top}e_i$ for column $i$. If a returned point satisfies $\abs{e_i^\top S^{-1}b}>2$, replace column $i$ by $b$ and restart the scan. The determinant is multiplied in absolute value by $\abs{e_i^\top S^{-1}b}>2$. Since the initial determinant is $\eta^d$ and Hadamard's inequality bounds every subsequent determinant by $D^d$, there are at most $d\log_2(D/\eta)$ replacements, with at most $2d$ weak optimizations per scan.

After a scan with no replacement, set $v_i=S^{-\top}e_i$ and let $m_i$ be the maximum of $\abs{v_i^\top x}$ over $C$. The two weak optimizations and the stopping condition give $m_i\le2+\eta\|v_i\|/8$, even if a returned point is outside $C$. The inner ball gives $m_i\ge\eta\|v_i\|$, whence $m_i\le2/(1-1/8)<3$. This holds for every column, proving~\eqref{eq:spanner}. Multiplying the scan and optimization counts gives the claimed complexity. The determinant argument is that of approximate barycentric spanners~\cite{awerbuch04}, with the weaker one-sided oracle guarantee.
\end{proof}

Apply Lemma~\ref{lem:spanner} to $C=\C_h$, initializing with the vectors $\eta e_i$, which satisfy both accepted inequalities without tests. Let $b_{h,1},\ldots,b_{h,d}$ be the resulting columns. Each gap parameter has coefficients bounded by three in this basis. Thus three times the sum of the columns dominates any gap up to an error from their possibly negative expected rewards. Define the stage-$(h-1)$ reward parameter
\begin{equation}\label{eq:rewardc}
          c_h=3\sum_{i=1}^d b_{h,i}.
\end{equation}

\begin{proposition}[Validated reward]\label{prop:reward}
On the same events as Lemma~\ref{lem:separate}, the parameter $c_h$ is computable by polynomially many test calls. For every prefix $\rho$ ending at action $h-1$ and every gap family member in~\eqref{eq:gapfamily},
\begin{align}
 \E_\rho g_{K_h(S_h)}(u,v)
 &\le x_\rho^\top c_h+18d\eta+6d r_-D_\rho,\label{eq:majorize}\\
 x_\rho^\top c_h
 &\le 3d(R/L)\E_\rho W_h(S_h)+9d\eta+3d r_+D_\rho,\label{eq:cost}\\
 \|c_h\|&\le3dD.\label{eq:csize}
\end{align}
\end{proposition}
\begin{proof}
Since $b_g\in\C_h$, by~\eqref{eq:spanner} write $b_g=\sum_i\alpha_i b_{h,i}$ with $\abs{\alpha_i}\le3$. Then
\begin{align*}
 x_\rho^\top b_g &\le 3\sum_i\abs{x_\rho^\top b_{h,i}}\\
 &=x_\rho^\top c_h+6\sum_i(-x_\rho^\top b_{h,i})_+\\
 &\le x_\rho^\top c_h+18d\eta+6d r_-D_\rho,
\end{align*}
where the last line is~\eqref{eq:acceptlower}, also valid for the initial columns. The identity~\eqref{eq:truegap} gives~\eqref{eq:majorize}. Summing~\eqref{eq:acceptupper} and using~\eqref{eq:prefixstats} gives~\eqref{eq:cost}. The column norm bound $D$ gives~\eqref{eq:csize}.
\end{proof}

We use the first inequality to establish optimism and the second to control the cost of the auxiliary payments. The reward need not be nonnegative at individual states.

\subsection{Additive compensation}\label{sec:optimism}
The residual in~\eqref{eq:majorize} is proportional to the widths before layer $h$. To compensate for it in the backward induction, we add state payments with coefficients that increase as the stage index decreases. For $h\in[H]$, set
\begin{equation}\label{eq:beta}
      \beta_h=6(H-h)Ld r_-.
\end{equation}
Thus $\beta_H=0$ and $\beta_{h-1}-\beta_h=6Ldr_-$. The augmented task pays:
\begin{itemize}
 \item the original reward at every action;
 \item $Lc_{h+1}^\top\phi_h(S_h,A_h)$ at action $h<H$, to cover the gap at the next state;
 \item $\beta_h W_h(S_h)$ on arrival at stage $h\ge2$, to compensate for the earlier-width errors of later layers.
\end{itemize}
There is no state payment at stage one, and we put $c_{H+1}=0$. For a fixed greedy suffix, let $Q_h^{\aug}$ be its action value \emph{after} receiving the state payment at $h$. Then
\begin{align}
 Q_h^{\aug}(s,a)
 ={}&r_h(s,a)+L c_{h+1}^\top\phi_h(s,a)\nonumber\\
 &+\E\big[Q_{h+1}^{\aug}(S',\pi_{h+1}(S'))+\beta_{h+1}W_{h+1}(S')\mid s,a\big],\label{eq:augrec}
\end{align}
with $Q_H^{\aug}=r_H$. Run PSDP for the augmented task using the fresh regressions of Section~\ref{sec:reg}, obtaining the main policy $\pi$. The true value of its suffix is $Q_h^{\aug}=\ip{w_h}{\phi_h}$; let $\wh w_h$ be the parameter used to choose $\pi_h$. The radius $R$ will be chosen so that
\begin{equation}\label{eq:mainradius}
      \|w_h-\wh w_h\|_{M_h}\le R\qquad(h\in[H]).
\end{equation}
The action payments are linear (possibly signed), and the width payments are Bellman-linear, so Lemma~\ref{lem:closure} applies. The next lemma bounds the expected value deficit by the cumulative width of the prefix.

\begin{lemma}[Expected optimism with additive debt]\label{lem:induction}
Assume~\eqref{eq:mainradius} and the validated-reward inequalities of Proposition~\ref{prop:reward}. For every $h\in[H]$ and every prefix $\rho$ ending at action $h$,
\begin{equation}\label{eq:induction}
 \E_\rho[Q_h^*(S_h,A_h)-Q_h^{\aug}(S_h,A_h)]
 \le18(H-h)Ld\eta+\beta_h\sum_{j\le h}\E_\rho W_j(S_j).
\end{equation}
\end{lemma}
\begin{proof}
At stage $H$, both action values equal the mean terminal reward and $\beta_H=0$. Suppose the claim holds at $h\ge2$. Fix a prefix $\rho$ ending at action $h-1$, put $r_h^{\rm est}=w_h-\wh w_h$, and extend $\rho$ by the greedy rule with parameter $w_h^*-r_h^{\rm est}$ at stage $h$. Denote this extension by $\rho^\circ$. Its last feature is $z^\circ(S_h)$ in Lemma~\ref{lem:bridge}. Extending the prefix does not change the distribution of any state through stage $h$.

By Lemma~\ref{lem:bridge} and the induction hypothesis,
\begin{align}
 &\E_\rho\left[V_h^*(S_h)-Q_h^{\aug}(S_h,\pi_h(S_h))\right]\nonumber\\
 &\quad\le \E_{\rho^\circ}\left[Q_h^*(S_h,A_h)-Q_h^{\aug}(S_h,A_h)\right]
        +\E_\rho g_{K_h(S_h)}(-r_h^{\rm est},w_h^*)\nonumber\\
 &\quad\le18(H-h)Ld\eta+\beta_h\sum_{j\le h}\E_\rho W_j(S_j)
        +L\E_\rho g_{K_h(S_h)}(-r_h^{\rm est}/L,w_h^*/L).\label{eq:bridgeind}
\end{align}
By~\eqref{eq:mainradius} and $\|w_h^*\|\le L$, the normalized directions in the last term satisfy~\eqref{eq:gapfamily}. Bound that term by $Lx_\rho^\top c_h+18Ld\eta+6Ldr_-D_\rho$ using~\eqref{eq:majorize}. Subtracting the original and augmented Bellman recursions at stage $h-1$ cancels the payment $Lx_\rho^\top c_h$ and the current width payment $\beta_h\E_\rho W_h$. Hence
\begin{align*}
 \E_\rho[Q_{h-1}^*-Q_{h-1}^{\aug}]
 &\le18(H-h+1)Ld\eta+(\beta_h+6Ld r_-)\sum_{j<h}\E_\rho W_j(S_j)\\
 &=18(H-h+1)Ld\eta+\beta_{h-1}\sum_{j\le h-1}\E_\rho W_j(S_j),
\end{align*}
by~\eqref{eq:beta}. The increment depends only on $r_-$, not on the upper-test error.
\end{proof}

\subsection{Performance of the augmented policy}\label{sec:performance}
It remains to relate the augmented value to the return of the same policy on the original task. The upper test bounds the auxiliary payments along that policy.

\begin{proposition}[One-reconstruction performance bound]\label{prop:performance}
Under the same conditions, the main policy satisfies
\begin{equation}\label{eq:performance}
 J^*-J(\pi)\le27HLd\eta+C_*\sum_{j=1}^H\E_\pi W_j(S_j),
\end{equation}
where
\begin{equation}\label{eq:Cstar}
 C_*=(3d+1)R+\beta_1+3HLd r_+.
\end{equation}
\end{proposition}
\begin{proof}
Apply Lemma~\ref{lem:bridge} and Lemma~\ref{lem:induction} to the initial-state distribution and the prefix consisting of the bridge action. This action leaves the initial-state distribution unchanged. By~\eqref{eq:gapbound}, the initial gap satisfies $g_{K_1}(-r_1^{\rm est},w_1^*)\le R W_1$, so
\[
 J^*-\E_\nu Q_1^{\aug}(S_1,\pi_1(S_1))
 \le18(H-1)Ld\eta+(\beta_1+R)\E_\nu W_1(S_1).
\]
The expectation of $Q_1^{\aug}$ equals $J(\pi)$ plus the expected auxiliary payments. For the prefix of $\pi$ ending at action $h-1$, the cost bound~\eqref{eq:cost} gives
\[
 L\E_\pi[c_h^\top\phi_{h-1}]
 \le3dR\E_\pi W_h+9Ld\eta+3Ld r_+\sum_{j<h}\E_\pi W_j.
\]
Sum over $h=2,\ldots,H$ and add the state payments $\sum_{h=2}^H\beta_h\E_\pi W_h$. The first-stage width is charged by the initial comparison, and later widths by the linear and state payments. Since $\beta_h\le\beta_1$ and each width appears at most $H$ times in the double sum, this gives~\eqref{eq:performance} with~\eqref{eq:Cstar}.
\end{proof}

\subsection{Closing the confidence radii}\label{sec:params}
Although the upper test depends on $R$, the compensation in~\eqref{eq:beta} depends only on $r_-$. The norm bound~\eqref{eq:csize} controls the absolute magnitude of the linear payments without invoking the upper test. Thus, with $L=BH$, $D=4B$ and $a_0=c_0B\sqrt\lambda$, we can choose
\begin{align}
 r_-&=a_0D,\label{eq:par1}\\
 \beta_h&=6(H-h)Ld r_-,\label{eq:par2}\\
 V_{\aug}&=H+3HLdD+\frac{12H^2Ld^2 r_-}{\sqrt\lambda},\label{eq:par3}\\
 R&=a_0V_{\aug},\label{eq:par4}\\
 V_+&=D+\frac{2dR}{L\sqrt\lambda},\qquad r_+=a_0V_+.\label{eq:par5}
\end{align}
To verify~\eqref{eq:par3}, the original rewards have total absolute magnitude at most $H$, each of the $H-1$ linear payments has magnitude at most $3LdD$, and the state payment at $h$ is at most $2d\beta_h/\sqrt\lambda$. Summing these absolute bounds controls every regression suffix uniformly over starting state-action pairs and greedy suffixes, with the already-incurred state payment omitted. The bound uses only the column norm constraints and is independent of $r_+$. Lemma~\ref{lem:stat} therefore yields~\eqref{eq:mainradius} for the stated $R$.

Using $H,d,B,\lambda\ge1$ gives the following bounds:
\begin{center}
\begin{tabular}{@{}ll@{}}
\toprule
Quantity & Upper bound up to universal constants\\
\midrule
$r_-$ & $B^2\sqrt\lambda$\\
$\beta_1$ & $H^2B^3d\sqrt\lambda$\\
$V_{\aug}$ & $H^3B^3d^2$\\
$R$ & $H^3B^4d^2\sqrt\lambda$\\
$V_+$ & $H^2B^3d^3$\\
$r_+$ & $H^2B^4d^3\sqrt\lambda$\\
$C_*$ & $H^4B^5d^4\sqrt\lambda$\\
\bottomrule
\end{tabular}
\end{center}
The order $r_-\to\beta_h\to V_{\aug}\to R\to r_+$ is acyclic: $r_+$ enters $C_*$ but not the augmented return scale. These quantities can all be fixed before reconstruction.

\section{The online algorithm and its analysis}\label{sec:online}
Proposition~\ref{prop:performance} bounds the loss of a reconstructed policy by its expected widths. We decrease these widths with designated exploration episodes and use separate episodes for regression and validation during reconstruction. Only designated episodes update the design matrices; all episodes start from the initial distribution.

\subsection{Exploration and reconstruction}
At an encountered stage-$h$ state $s$, choose a pair $(i,\sigma)$ uniformly from $[d]\times\{-1,+1\}$. Execute the greedy action with direction $\sigma f_i$, where $f_i$ is the whitening direction for the current frozen matrix $M_h$. Denote this action rule by $\mathsf{Explore}(M_h)$. If $a$ is the resulting random action, then
\begin{equation}\label{eq:explorewidth}
 W_{M_h}(s)\le2d\,\E\big[\|\phi_h(s,a)\|_{M_h^{-1}}\mid s\big].
\end{equation}
Indeed, each of the $2d$ support-function values in~\eqref{eq:width} is at most the norm of its maximizing feature after whitening, including when that support value is negative.

Run $T$ rounds, with $H$ exploration episodes per round, one designated for each stage. Let $\tau$ be the last reconstruction round. To limit the number of regression and validation calls, reconstruct at $t=1$ or whenever
\begin{equation}\label{eq:trigger}
       \det M_{h,t}>2\det M_{h,\tau}\quad\text{for some }h.
\end{equation}
At reconstruction, freeze the designs and prefix lists, compute $c_2,\ldots,c_H$, and run PSDP on the augmented task to obtain $\pi_t$; between reconstructions retain the previous policy. For each stage $h$, follow $\pi_t$ through action $h-1$ and apply $\mathsf{Explore}(M_{h,\tau})$ at action $h$. Store this prefix as $\mu_{h,t}$ and record its last feature; no later observations are used in the update. All $H$ prefixes are fixed before any designated episode of round $t$ is drawn.

\begin{figure}[!tbp]
\centering
\begin{minipage}{0.98\linewidth}
\hrule\vspace{6pt}
\textbf{Algorithm 1. Validated Bellman Spanner RL}
\vspace{5pt}\hrule\vspace{5pt}
\textbf{Input:} $H,d,B,\epsilon,\delta$; parameters $\lambda,T,\eta,Q_0,n_{\rm val}$ as below.\\
\textbf{Initialize:} $M_{h,1}=\lambda I$; empty prefix lists for each $h$. Set $\tau=1$.
\begin{enumerate}[label=\arabic*.,leftmargin=2em]
\item For $t=1,\ldots,T$:
  \begin{enumerate}[label=(\alph*),leftmargin=2em]
  \item If $t=1$ or~\eqref{eq:trigger} holds, set $\tau=t$ and freeze the design matrices and prefix lists.
    \begin{itemize}[leftmargin=1.5em]
    \item Compute the widths~\eqref{eq:width} from the frozen matrices.
    \item For $h=2,\ldots,H$, run the spanner procedure of Section~\ref{sec:spanner}, with the two fresh-sample validation tasks of Lemma~\ref{lem:separate}. Set $c_h$ as in~\eqref{eq:rewardc}.
    \item Run PSDP for the augmented task~\eqref{eq:augrec} and store its greedy policy as $\pi_t$.
    \end{itemize}
  \item Otherwise set $\pi_t=\pi_{t-1}$.
  \item For each $h$, form the exploration prefix $\mu_{h,t}$ from the main policy through $h-1$ and $\mathsf{Explore}(M_{h,\tau})$ at $h$.
  \item Execute each prefix in a new episode. Store its designated feature $\chi_{h,t}$ and its executable rule. Set $M_{h,t+1}=M_{h,t}+\chi_{h,t}\chi_{h,t}^\top$.
  \end{enumerate}
\item Evaluate each distinct main policy on independent episodes and output the policy with largest empirical original return.
\end{enumerate}
\hrule\vspace{4pt}
\end{minipage}
\end{figure}
During step 1(a) the designs and prefix lists are held fixed, and only steps 1(c)--(d) update them.

\subsection{Number of reconstructions}
Write $S$ for the number of reconstructions. The potential
\[
       \Phi_t=\sum_{h=1}^H\log\det M_{h,t}
\]
is nondecreasing and increases by more than $\log 2$ between consecutive reconstructions. Since $\tr(M_{h,t})\le\lambda d+t-1$, the arithmetic-geometric mean inequality gives
\begin{equation}\label{eq:switches}
 S\le 1+Hd\log_2\left(1+\frac{T}{\lambda d}\right).
\end{equation}
For every round $t$ with most recent reconstruction $\tau$, we have $M_{h,\tau}\preceq M_{h,t}$ and $\det M_{h,t}\le2\det M_{h,\tau}$. All eigenvalues of $M_{h,\tau}^{-1/2}M_{h,t}M_{h,\tau}^{-1/2}$ are at least one and their product is at most two. Therefore
\begin{equation}\label{eq:lazycompare}
 M_{h,t}\preceq2M_{h,\tau},\qquad
 M_{h,\tau}^{-1}\preceq2M_{h,t}^{-1}.
\end{equation}
As in determinant-based low-switching algorithms~\cite{wang21switch}, the same trigger bounds both the number of reconstructions and the change in design since the previous reconstruction.

\subsection{The exploration potential}
Work on the intersection of the regression and validation events. For each round $t$, rollout expectations are taken under the original MDP conditional on the history preceding that round's designated executions, not conditional on the good events. The performance bound applies to each $\pi_t$ with the widths from its last reconstruction, $W_{h,t}=W_{M_{h,\tau}}$. Let $C_{h,t}$ be the conditional second moment in~\eqref{eq:covdef} under this history. Since the exploration prefix agrees with $\pi_t$ before action $h$, their stage-$h$ state distributions coincide. Thus~\eqref{eq:explorewidth} and Jensen's inequality, followed by~\eqref{eq:lazycompare} and~\eqref{eq:covcomparison}, give
\begin{align}
 \E_{\pi_t} W_{h,t}(S_h)
 &\le 2d\sqrt{\tr(M_{h,\tau}^{-1}C_{h,t})}\nonumber\\
 &\le4d\sqrt{\tr(G_{h,t}^{-1}C_{h,t})}.\label{eq:widthtrace}
\end{align}
We bound the sum of these population leverage scores directly.

\begin{lemma}[Population elliptical potential]\label{lem:potential}
For each stage $h$, regardless of how the policies are chosen,
\begin{equation}\label{eq:potbound}
 \sum_{t=1}^T\tr(G_{h,t}^{-1}C_{h,t})\le2d\log\left(1+\frac{T}{\lambda d}\right).
\end{equation}
\end{lemma}
\begin{proof}
We have $G_{h,t+1}=G_{h,t}+C_{h,t}$, $C_{h,t}\succeq0$, and $\tr C_{h,t}\le1$. Because $G_{h,t}\succeq I$, the trace of $A_t=G_{h,t}^{-1/2}C_{h,t}G_{h,t}^{-1/2}$ is at most one. Hence
\[
 \log\frac{\det G_{h,t+1}}{\det G_{h,t}}
 =\log\det(I+A_t)\ge\log(1+\tr A_t)\ge\tfrac12\tr A_t.
\]
For the first inequality, expand the product of $1+\lambda_i(A_t)$ and retain the constant and linear terms. Sum over $t$ and bound the terminal determinant by the trace to obtain~\eqref{eq:potbound}. The argument is pathwise and requires no independence of the $C_{h,t}$.
\end{proof}
From~\eqref{eq:widthtrace} and Cauchy--Schwarz, we obtain
\begin{equation}\label{eq:avgwidth}
 \frac1T\sum_{t=1}^T\sum_{h=1}^H\E_{\pi_t}W_{h,t}(S_h)
 \le 4\sqrt{2}Hd^{3/2}\sqrt{\frac{\log(1+T/(\lambda d))}{T}}.
\end{equation}
Applying Proposition~\ref{prop:performance} at all rounds now yields
\begin{equation}\label{eq:avggap}
 \frac1T\sum_{t=1}^T(J^*-J(\pi_t))
 \le27HLd\eta+4\sqrt{2}C_*Hd^{3/2}\sqrt{\frac{\log(1+T/(\lambda d))}{T}}.
\end{equation}
This average concerns only the main policies; the reconstruction episodes are counted below.

\subsection{Choice of parameters and sample complexity}\label{sec:complexity}
Take $0<\epsilon,\delta<1$, and set
\begin{equation}\label{eq:etachoice}
 \eta=\frac{\epsilon}{108HLd}.
\end{equation}
The first term in~\eqref{eq:avggap} is then at most $\epsilon/4$. Let $\ell=\log(cHBd/(\epsilon\delta))$ for a sufficiently large absolute $c$. We use
\begin{equation}\label{eq:parameters}
 \lambda=\left\lceil C_\lambda d\ell\right\rceil,\qquad
 T=\left\lceil C_T H^{10}B^{10}d^{12}\epsilon^{-2}\ell^2\right\rceil,
\end{equation}
where $C_\lambda,C_T$ are sufficiently large absolute constants. The integer regularization parameter $\lambda$ will also be useful for rational whitening. Equivalently one may set $\ell=\lceil\log_2(cHBd/(\epsilon\delta))\rceil$, adjusting absolute constants. Use radii~\eqref{eq:par1}--\eqref{eq:par5}. The bound on $C_*$ in~\eqref{eq:avggap} implies that the second term is at most $\epsilon/4$ if $C_T$ is a sufficiently large constant multiple of $C_\lambda$. The logarithms of $T$ and $D/\eta$ are $O(\ell)$.

By~\eqref{eq:switches}, there are $O(Hd\ell)$ reconstructions. Each computes at most $H-1$ spanners, with $O(d^4\ell^3)$ separation calls apiece (Lemma~\ref{lem:spanner}). A call uses at most two PSDP runs of at most $H-1$ stages and two independent validation batches. The augmented PSDP uses another $H$ regressions. Consequently the deterministic cap
\[
             Q_0=\left\lceil C_Q H^3d^5\ell^4\right\rceil
\]
for sufficiently large absolute $C_Q$ bounds both the regression calls and the validation batches. Stop and return an arbitrary policy if this budget is exhausted. The preceding count ensures completion on the joint concentration event, while the cap bounds the running time even off that event. Since $\log T,\log Q_0=O(\ell)$, choose $C_\lambda$ large enough for~\eqref{eq:lambda} with failure probability $\delta/3$. The logarithmic dependence on the absolute constants in the cap and in~\eqref{eq:parameters} is absorbed into $C_\lambda$, so the budgets are fixed before data collection.

Choose $n_{\rm val}$ according to~\eqref{eq:validationn}, with $\delta'=\delta/3$. Substitution of the bound on $V_+$ and~\eqref{eq:etachoice} gives
\begin{equation}\label{eq:nvalbound}
 n_{\rm val}=\softO(H^8B^8d^8\epsilon^{-2}).
\end{equation}
The two statistical events thus have joint probability at least $1-2\delta/3$. On their intersection,~\eqref{eq:avggap} is at most $\epsilon/2$. In particular, at least one stored main policy has original return at least $J^*-\epsilon/2$.

To select a single deterministic Markov policy, evaluate each of the at most $S$ stored main policies on $\lceil c H^2\epsilon^{-2}\log(c(S+1)/\delta)\rceil$ independent original-reward episodes. Hoeffding's inequality ensures, conditional on the stored policies, that all empirical means have error at most $\epsilon/4$ with probability at least $1-\delta/3$. Choosing the largest estimate returns a policy of value at least $J^*-\epsilon$. Alternatively, without this last evaluation, a mixture that selects a main policy uniformly over the $T$ exploration rounds and executes it for the entire episode has expected suboptimality at most $\epsilon/2$ on the joint event.

The total episode count is at most
\begin{equation}\label{eq:totalN}
 HT + Q_0(T+n_{\rm val}) + O\left(SH^2\epsilon^{-2}\log\frac{c(S+1)}{\delta}\right).
\end{equation}
The terms count designated exploration, fresh regressions and validation, and final policy evaluation. Each regression uses at most $T$ episodes, and~\eqref{eq:nvalbound} is at most the order of $T$ up to logarithms. Substituting~\eqref{eq:parameters} and the call cap into~\eqref{eq:totalN} yields
\[
               N=\softO(H^{13}B^{10}d^{17}\epsilon^{-2}).
\]
When $H=1$, there are no spanners, the augmented task is the original task, and the same bounds apply.

Each regression executes stored prefixes followed by fixed greedy suffixes and solves a $d$-dimensional ridge system. Trajectories have length at most $H$, and computing a width uses $2d$ maximizations over $\A$, implementable by enumeration. A stored prefix consists of greedy parameters and one signed-coordinate exploration rule, rather than a recursive construction of the earlier policies. Lemma~\ref{lem:spanner} and Appendix~\ref{app:ellipsoid} give polynomial arithmetic complexity for the optimization routines. Together with the episode and call budgets, these observations prove the running time in Theorem~\ref{thm:main}.

\subsection{Discussion}\label{sec:discussion}
The separation cuts rely on exact completeness for the auxiliary tasks, so extending the result to nonzero inherent Bellman error requires controlling misspecified cuts. Another question is whether the dependence on $H$ and $d$ can be reduced by reusing the regression data across separation calls instead of repeatedly executing all stored prefixes. Our complexity bound is in the arithmetic model; Appendix~\ref{app:implementation} specifies this model and describes rational whitening.

\appendix
\section{Concentration for the frozen designs}\label{app:concentration}
We prove the covariance comparisons first, then bound the ridge estimation error conditional on a fresh design. Both arguments allow adaptive reconstruction times.

\subsection{Covariance comparison}
Consider a sequence of random features $X_i$ of norm at most one, with conditional second moment $C_i$ given the history before $X_i$. For a fixed unit vector $v$, put $Z_i=(v^\top X_i)^2\in[0,1]$ and $m_i=\E[Z_i\mid\mathcal F_{i-1}]$. Convexity of the exponential gives, for any real $\theta$,
\[
 \E[e^{\theta Z_i}\mid\mathcal F_{i-1}]
 \le 1+(e^\theta-1)m_i\le e^{(e^\theta-1)m_i}.
\]
Consequently $\exp(\theta\sum_{i\le n} Z_i-(e^\theta-1)\sum_{i\le n}m_i)$ is a nonnegative supermartingale. Markov's inequality at a fixed $n$ with $\theta=\pm1/2$ yields, except on an event of probability at most $2e^{-q}$,
\begin{equation}\label{eq:scalarconcentration}
 2(1-e^{-1/2})\sum_{i\le n}m_i-2q
 \le\sum_{i\le n}Z_i
 \le2(e^{1/2}-1)\sum_{i\le n}m_i+2q.
\end{equation}
The coefficients are respectively greater than $3/4$ and less than $3/2$. Write $A_n=\sum X_iX_i^\top$, $C_n=\sum C_i$. On the event above, for $2q\le\lambda/8$, at a fixed unit $v$ we have
\begin{align*}
 v^\top(A_n-\tfrac12 C_n+\tfrac12\lambda I)v&\ge3\lambda/8,\\
 v^\top(2C_n-A_n+\lambda I)v&\ge7\lambda/8.
\end{align*}
For $n\le T$ the operator norms of the two matrices in these quadratic forms are at most $3(T+\lambda)$. Choose a fixed Euclidean $\xi$-net of the unit sphere with $\xi=\lambda/[100(T+\lambda)]$. A maximal separated set and the volume bound give a net of size at most $(1+2/\xi)^d$. For a symmetric matrix $B_0$ with operator norm at most $3(T+\lambda)$ and unit vectors $u,v$ at distance at most $\xi$, the difference in their quadratic forms is at most $6(T+\lambda)\xi<\lambda/8$. Therefore the two inequalities extend to every unit vector, implying
\begin{equation}\label{eq:matrixcomparison}
 \tfrac12(\lambda I+C_n)\preceq\lambda I+A_n\preceq2(\lambda I+C_n).
\end{equation}
The original designated samples at each stage form such an adapted sequence. The conditional second moment $C_{h,i}$ is defined after selecting the round-$i$ prefix and before executing it. The filtration can include all previous reconstruction samples and all choices made before the corresponding designated execution. A union bound over the sphere net, $H$ stages, and $T+1$ possible lengths proves the first comparison in~\eqref{eq:covcomparison}. The logarithm of the net size is $O(d\log(2+T))$ since $\lambda\ge1$.

For a fresh regression, condition on the previous information, including the prefix list, task, and suffix. With the fresh randomization specified in Section~\ref{sec:reg}, the replayed features are conditionally independent with second moments $C_{h,i}$, so~\eqref{eq:matrixcomparison} holds conditionally. A union bound over the at most $Q_0$ calls gives the second comparison in~\eqref{eq:covcomparison}; a sufficiently large constant in~\eqref{eq:lambda} gives the stated failure probability. This conditioning uses no future policy choices for old samples.

\subsection{Fresh regression errors}
Condition on the history before a regression call. Although prefixes may differ across samples, the suffix is fixed and its remaining action value is linear, so the conditional label mean given $X_i$ is $X_i^\top w$. Given all new $X_i$, the residuals $\xi_i=Y_i-X_i^\top w$ are independent, mean zero, and bounded in absolute value by $2V$. With $\Sigma$ defined in~\eqref{eq:ridge}, let
\[
       Z=\Sigma^{-1/2}\sum_i X_i\xi_i.
\]
For a fixed unit vector $v$, the coefficients $\alpha_i=v^\top\Sigma^{-1/2}X_i$ satisfy $\sum_i\alpha_i^2\le1$. Hoeffding's exponential bound gives
\[
       \Prb(\abs{v^\top Z}>z\mid X_1,\ldots,X_{t-1})
       \le2\exp(-z^2/(8V^2)).
\]
A $1/2$-net with at most $5^d$ points controls $\|Z\|$ within a factor of two, since a unit maximizing direction can be approximated within $1/2$. Consequently, with conditional failure probability at most $\delta/[c(Q_0+1)]$,
\[
       \|Z\|\le c V\sqrt{d+\log(c(Q_0+1)/\delta)}.
\]
The algebraic ridge identity $\wh w-w=\Sigma^{-1}(\sum_i X_i\xi_i-\lambda w)$ implies
\[
       \|\wh w-w\|_\Sigma\le\|Z\|+\sqrt\lambda\|w\|
       \le cBV\sqrt\lambda,
\]
using~\eqref{eq:lambda} and $B\ge1$. The matrix comparisons give $M_{h,t}\preceq4\Sigma$, hence~\eqref{eq:conf} with a larger constant. With no observations the bound follows from $\|w\|\le BV$. Here $V$ is the suffix-return bound. A union bound over the actual calls, conditioning at their start times, completes the proof; no uniform concentration over auxiliary tasks is needed.

\section{Weak optimization using only valid cuts}\label{app:ellipsoid}
We give the ellipsoid-based weak optimization procedure~\cite{gls88} used in Lemma~\ref{lem:spanner}. Let $C$ be compact and convex, with $\eta\B\subseteq C\subseteq D\B$. The oracle returns a cut containing $C$ and excluding the query, or accepts a point of norm at most $D$, possibly outside $C$. Initialize with the accepted point $0$, as permitted by the tests in Section~\ref{sec:cert}.

For a unit vector $v$, put $m=\max_{x\in C}v^\top x\in[\eta,D]$. Given $t\in[0,D]$, seek an accepted point $b$ with $v^\top b\ge t$, starting from the ball of radius $D$. At the center $b$ of the current ellipsoid, use the cut $v^\top x\ge t$ if the threshold fails; otherwise call the oracle and return on acceptance. For each cut, retain the central halfspace with the same normal and containing the cut side. Every such halfspace contains $C\cap\{v^\top x\ge t\}$, although an accepted point need not belong to $C$.

For $d\ge2$, write the current ellipsoid as $E(b,P)=\{x:(x-b)^\top P^{-1}(x-b)\le1\}$. The central cut is $a^\top(x-b)\le0$, $a\ne0$. The update is
\begin{align*}
 b'&=b-\frac{Pa}{(d+1)\sqrt{a^\top Pa}},\\
 P'&=\frac{d^2}{d^2-1}\left(P-\frac{2}{d+1}\frac{Pa a^\top P}{a^\top Pa}\right).
\end{align*}
To verify containment, transform the current ellipsoid to the unit ball and the cut to $x_1\le0$. The new center is $-e_1/(d+1)$ and its semiaxes are $d/(d+1)$ in the first direction and $d/\sqrt{d^2-1}$ in the remaining directions. For $-1\le x_1\le0$, $\sum_{i>1}x_i^2\le1-x_1^2$, substitution in the new ellipsoid inequality gives an upper bound of $1+2(d+1)(x_1^2+x_1)/d^2\le1$. This proves containment. The volume ratio is
\[
 \left(\frac{d^2}{d^2-1}\right)^{d/2}\sqrt{\frac{d-1}{d+1}}
 \le \exp\left(-\frac1{2(d+1)}\right).
\]
For the inequality, use $\log(1+x)\le x$ and $\log((1-z)/(1+z))\le-2z$ with $z=1/d$. The resulting bound on the log ratio is $d/[2(d^2-1)]-1/d\le-1/[2(d+1)]$. For $d=1$ simply halve the interval.

Fix $\gamma=\eta/16$. If $t\le m-\gamma$, let $b^*\in C$ attain $m$. With $\alpha=\gamma/(4D)$, the set $(1-\alpha)b^*+\alpha\eta\B$ lies inside $C$ and satisfies the threshold, since each of its points has objective at least $m-\alpha(D+\eta)\ge m-\gamma/2$. Its radius is $r=\eta\gamma/(4D)$. After $\lceil 2(d+1)d\log(D/r)\rceil+2$ central cuts the ellipsoid would have volume smaller than this ball. Thus acceptance occurs within that budget when $t\le m-\gamma$. For any $t$, report failure if the budget is exhausted. Validity of the cuts implies that failure certifies $t>m-\gamma$, rather than infeasibility of the exact intersection.

Binary search on $[0,D]$, storing an accepted point of objective at least zero at the initial lower endpoint. On success, move the lower endpoint to the tested threshold and retain the returned point; on failure move the upper endpoint to that threshold. Every upper endpoint is at least $m-\gamma$. When the interval length is at most $\gamma$, the stored point has objective at least $m-2\gamma=m-\eta/8$, regardless of whether its objective exceeds $m$. There are $O(\log(2D/\eta))$ feasibility calls, each taking $O(d^2\log(2D/\eta))$ iterations. All cut normals in our application are explicit (from the ball, objective, or empirical features), and each ellipsoid update uses finite-dimensional arithmetic operations.

\section{Implementation and scope of the computational bound}\label{app:implementation}
The arithmetic model in Theorem~\ref{thm:main} counts real arithmetic, comparisons, square roots, and feature evaluations at encountered states. True Bellman parameters are analysis quantities; the algorithm neither computes them nor enumerates the state space. Policies are stored as real coefficient vectors. Greedy maximization uses inner products followed by feature-coordinate comparisons, without explicit infinitesimal perturbations.

For rational features, one can use rational whitening directions at a constant-factor cost. The integer choice of $\lambda$ in~\eqref{eq:parameters} ensures that $M=\lambda I+\sum_i\chi_i\chi_i^\top$ is rational and positive definite. If desired, the dyadic-log choice of $\ell$ following~\eqref{eq:parameters} can be computed by repeated doubling and comparisons for rational inputs, with integer constants. Positive definiteness ensures that elimination without pivoting gives a rational $LDL^\top$ factorization $M=L_0D_0L_0^\top$, with $L_0$ unit lower triangular and $D_0$ positive diagonal. For each $i$, choose a power of two $q_i=2^{k_i}$, $k_i\in\mathbb Z$, with $D_{0,ii}\le q_i^2\le4D_{0,ii}$. Put $F=\diag(q_i^{-1})L_0^{-1}$. Then
\[
 F^\top F\preceq M^{-1}\preceq4F^\top F.
\]
Use twice the sum in~\eqref{eq:width} with these directions in place of exact whitening. The first bound in~\eqref{eq:widthprops} remains valid because $\|z-z'\|_{M^{-1}}\le2\|F(z-z')\|$. The second bound and~\eqref{eq:explorewidth} hold with $4d$ replacing $2d$. The rounding of $\lambda$ preserves~\eqref{eq:lambda}. Replacing the corresponding absolute constants in the radius and sample-budget definitions leaves the polynomial exponents unchanged. The covariance comparisons and determinant tests need no matrix square root in their implementation. A bit-complexity bound for the full algorithm would additionally require specifying feature and reward encodings and analyzing ellipsoid rounding. The theorem is stated in the arithmetic model.

\section*{AI disclosure}
ChatGPT was used to assist in developing, checking, and refining parts of the proofs, as well as in drafting and revising the manuscript.

\setlength{\bibsep}{0pt}

\end{document}